\documentclass[10pt]{article}
\usepackage[a4paper,margin=0.9in]{geometry}
\usepackage{fontspec}
\usepackage{microtype}
\usepackage{amsmath,amssymb}
\usepackage{booktabs,multirow,tabularx,array}
\usepackage{graphicx}
\usepackage{xcolor}
\usepackage[numbers,sort&compress]{natbib}
\usepackage[hidelinks]{hyperref}
\usepackage{caption,subcaption}
\usepackage{enumitem}
\usepackage{float}
\usepackage{placeins}  
\usepackage{tikz}
\usetikzlibrary{positioning,arrows.meta,fit,backgrounds}
\usepackage{polyglossia}  
\setmainlanguage{english}
\setotherlanguage{arabic}
\newfontfamily\arabicfont[Script=Arabic,Scale=1.0,BoldFont=Amiri-Bold.ttf]{Amiri-Regular.ttf}
\newcommand{\ar}[1]{\textarabic{#1}}

\setlist{itemsep=1pt,topsep=3pt}
\makeatletter
\renewcommand\paragraph{\@startsection{paragraph}{4}{\z@}{1.1ex \@plus .4ex \@minus .2ex}{-0.8em}{\normalfont\normalsize\bfseries}}
\makeatother
\newcommand{\best}[1]{\textbf{#1}}

\makeatletter
\newcommand{\nuqtatitle}{%
  \begin{center}
    {\rule{\linewidth}{0.8pt}\par\vspace{9pt}}
    {\fontsize{19}{23}\selectfont\bfseries Nuqta OCR: Open Vision-Language Models for\\[2pt] Arabic Document OCR with Faithful Diacritics (Tashkeel)\par}
    \vspace{8pt}{\rule{\linewidth}{0.4pt}\par}
    \vspace{12pt}
    {\large Salah AlHaismawi$^{*}$ \qquad Mohamed Saleh Tulib \qquad Ahmed ElSayed Mohamed Ibrahim\par}
    \vspace{6pt}
    {\small Independent researchers\par}
    \vspace{2pt}{\small $^{*}$Corresponding author: \href{mailto:salah322s1@gmail.com}{\texttt{salah322s1@gmail.com}}\par}
    \vspace{7pt}
    {\small \href{https://huggingface.co/SalahALHaismawi/Nuqta-Arabic-OCR-4B}{\texttt{huggingface.co/SalahALHaismawi/Nuqta-Arabic-OCR-4B}}
     \quad$\cdot$\quad \href{https://github.com/SalahAlHaismawi/nuqta-ocr}{\texttt{github.com/SalahAlHaismawi/nuqta-ocr}}\par}
    \vspace{4pt}{\small December 2026\par}
  \end{center}
  \vspace{6pt}}
\makeatother
\hypersetup{pdftitle={Nuqta OCR: Open Vision-Language Models for Arabic Document OCR with Faithful Diacritics (Tashkeel)},
            pdfauthor={Salah AlHaismawi, Mohamed Saleh Tulib, Ahmed ElSayed Mohamed Ibrahim}}

\begin{document}
\nuqtatitle

\renewcommand{\abstractname}{\normalsize Abstract}
\begin{abstract}
We present \emph{Nuqta OCR}, two open-weights vision-language models for Arabic document OCR, at 0.89B and 4.75B
parameters. Both read books, scans, photos, tables, IDs and passports into plain text or Markdown with HTML tables,
and both copy the diacritics (\emph{tashkeel}) printed on the page and rarely add any: 0.08 and 0.16 invented marks
per 100 letters on held-out pages. On KITAB-Bench the 4.75B model reaches a macro character error rate of 0.111,
against 0.13 for the best published system, and the 0.89B model is level with that system at 0.132. On Misraj-DocOCR
the 4.75B model reaches MARS 81.0 against 77.8 for the best published system; the 0.89B model scores 76.3 and runs
fully offline on a phone. Five steps have a measured effect: label audits with annealing on clean data,
\emph{counterfactual twins} (the same text rendered with different or no marks), \emph{loop-targeted reinforcement
learning} that branches rollouts where a greedy reading starts to repeat, a \emph{page rule} that enlarges small
pages to the training resolution, and two inserted full-attention layers. A \emph{mark survival ledger} and a
\emph{dot-survival check} showed no measurable effect in short controlled runs. Against public references that keep
the printed marks, on Misraj-DocOCR and KITAB-Bench's SynthesizeAR lines, diacritic F1 is 0.88 to 0.93, against 0.72
to 0.78 for two other open systems. Weights, library, scorer and predictions are public.
\end{abstract}

\begin{figure}[!h]
  \centering
  \includegraphics[width=\linewidth]{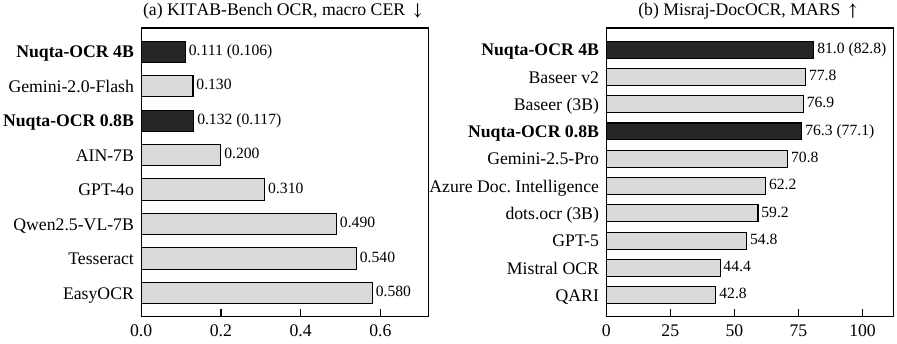}
  \caption{Nuqta against published results on the two public Arabic document benchmarks, with images as given; in brackets, at the recommended input size (\S\ref{sec:eval}).
  Other systems' numbers are those published by the KITAB-Bench authors and by Misraj. Full tables in
  \S\ref{sec:eval}.}
  \label{fig:bench}
\end{figure}

\section{Introduction}

Arabic OCR has two properties that general document models handle poorly. First, the letters that matter are
separated by dots: \ar{ب ت ث ن ي} share one skeleton, as do \ar{ر ز} and \ar{د ذ}, and a model that is unsure of a
dot will fall back on its language prior and write a plausible word that is not on the page. Second, Arabic text is
usually printed without short vowels, but religious, educational and literary text is printed with them, sometimes
only on a few ambiguous words. A faithful reader must copy exactly the marks that are printed, neither dropping them
on vocalized text nor inventing them on bare text. Language-model priors push the other way. They know how a word
\emph{should} be vocalized and are tempted to write it.

Public Arabic OCR benchmarks do not score diacritics: KITAB-Bench~\citep{kitab2025} and Misraj-DocOCR~\citep{baseer2025}
both remove them before scoring. We report the benchmark numbers as published, and we measure faithfulness
separately: on our own held-out sets, and against the references of three public sets that keep the printed marks
(\S\ref{sec:eval}). Reading every dot and mark exactly as printed is the standard we train and score against, and
those sections report how close each model comes to it.

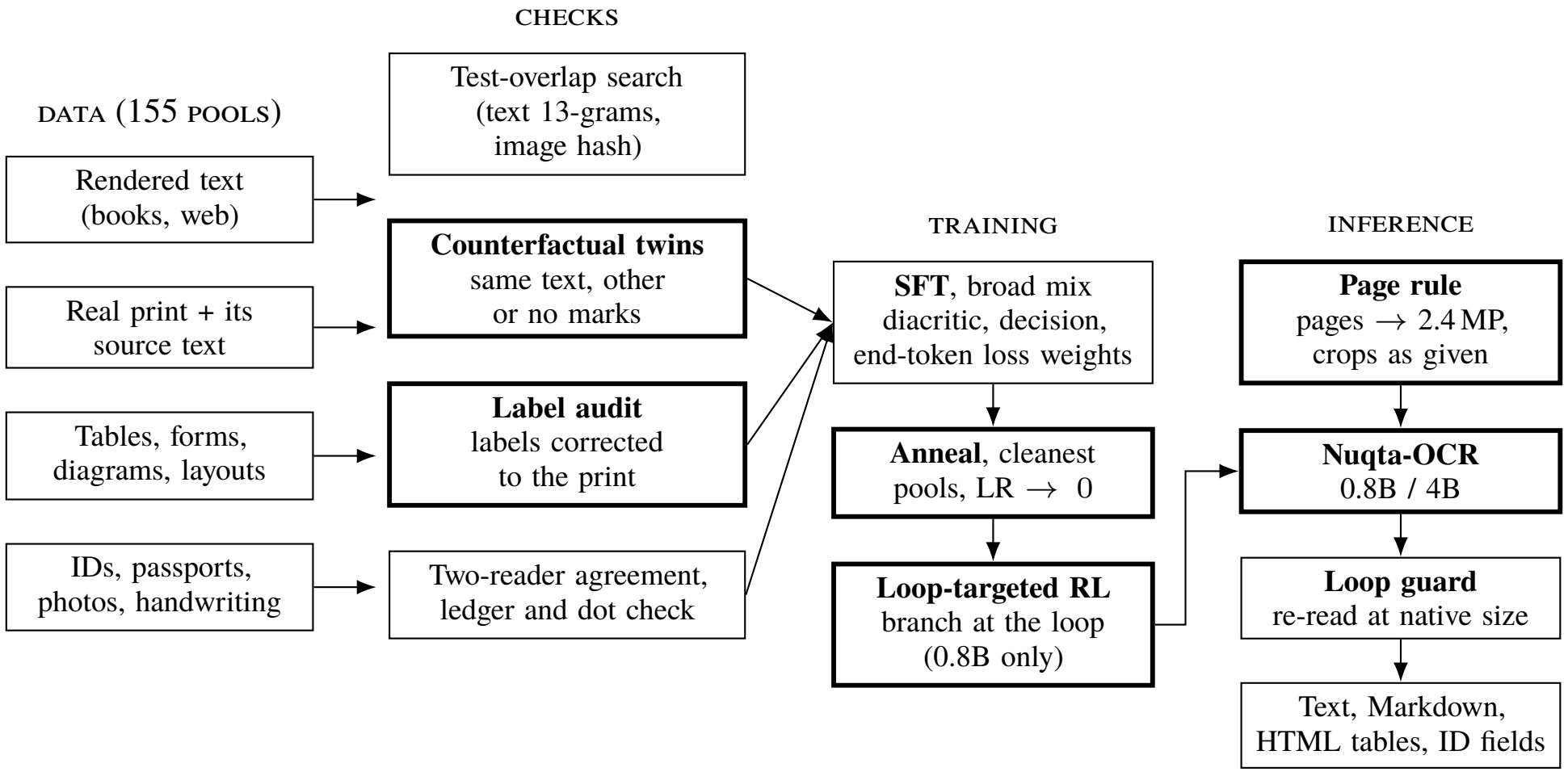
\begin{figure}[t]
  \centering
  \begin{tikzpicture}[font=\rmfamily\scriptsize, node distance=3.5mm and 4mm,
      box/.style={draw=black, line width=0.4pt, align=center, inner sep=3pt, text width=#1},
      box/.default=23mm, hl/.style={box=#1, line width=1.1pt},
      arr/.style={-{Latex[length=1.6mm]}, line width=0.4pt}, lab/.style={font=\rmfamily\scshape\footnotesize}]
    \node[box] (ren) {Rendered text\\(books, web)};
    \node[box, below=of ren] (real) {Real print + its\\source text};
    \node[box, below=of real] (str) {Tables, forms,\\diagrams, layouts};
    \node[box, below=of str] (ids) {IDs, passports,\\photos, handwriting};
    \node[hl=27mm, right=6mm of real, yshift=4mm] (led) {\textbf{Counterfactual twins}\\same text, other or no marks};
    \node[hl=27mm, below=of led] (dot) {\textbf{Label audit}\\labels corrected to the print};
    \node[box=27mm, below=of dot] (agr) {Two-reader agreement,\\ledger and dot check};
    \node[box=27mm, above=of led] (con) {Test-overlap search\\(text 13-grams, image hash)};
    \node[box=24mm, right=7mm of dot, yshift=10mm] (sft) {\textbf{SFT}, broad mix\\diacritic, decision,\\end-token loss weights};
    \node[hl=24mm, below=of sft] (ann) {\textbf{Anneal}, cleanest\\pools, LR $\to 0$};
    \node[hl=24mm, below=of ann] (rl) {\textbf{Loop-targeted RL}\\branch at the loop\\(0.8B only)};
    \node[hl=24mm, right=7mm of sft] (rule) {\textbf{Page rule}\\pages $\to$ 2.4\,MP,\\crops as given};
    \node[box=24mm, below=of rule, line width=1.1pt] (model) {\textbf{Nuqta-OCR}\\0.8B / 4B};
    \node[box=24mm, below=of model] (guard) {\textbf{Loop guard}\\re-read at native size};
    \node[box=24mm, below=of guard] (out) {Text, Markdown,\\HTML tables, ID fields};
    \foreach \a in {ren,real,str,ids} \draw[arr] (\a.east) -- ([xshift=-1mm]agr.west |- \a.east);
    \draw[arr] (led.east) -- (sft.west);
    \draw[arr] (dot.east) -- (sft.west);
    \draw[arr] (agr.east) -- (sft.west);
    \draw[arr] (sft) -- (ann); \draw[arr] (ann) -- (rl);
    \draw[arr] (rule) -- (model); \draw[arr] (model) -- (guard); \draw[arr] (guard) -- (out);
    \draw[arr] (rl.east) -- ++(2.5mm,0) |- (model.west);
    \node[lab, above=1mm of ren] {data (155 pools)};
    \node[lab, above=1mm of con] {checks};
    \node[lab, above=1mm of sft] {training};
    \node[lab, above=1mm of rule] {inference};
  \end{tikzpicture}
  \caption{Overview. Every label is exact by construction or verified; heavy boxes mark the steps with a measured effect
  (\S\ref{sec:analysis}).}
  \label{fig:overview}
\end{figure}

This report describes how we built Nuqta OCR between 23 September and 18 October 2026, on one workstation GPU plus
rented cloud GPUs.
Figure~\ref{fig:overview} shows the pipeline. Beyond the techniques, we contribute two open models (Apache-2.0), of which the larger is first among
published results on both benchmarks (Fig.~\ref{fig:bench}); lessons on where accuracy came from
(\S\ref{sec:analysis}); and an
evaluation built to be checked: an image-level search for benchmark images in our training data, a check that our Misraj-DocOCR scorer reproduces
Misraj's own published numbers, diacritic scores against public references, bootstrap confidence intervals, and our
exact predictions for anyone to re-score.

\paragraph{Findings in brief.} Five techniques have a measured
effect: annealing on audited data, counterfactual twins, loop-targeted RL, the page rule and two inserted attention
layers. Three show none in short controlled runs: the mark survival ledger, the dot-survival check and the extra
loss weight on decision tokens. Reading dots depends mostly on input size. The 4.75B model is ahead of
every published result on both public benchmarks, clearly on KITAB-Bench and narrowly on Misraj-DocOCR, and the
0.89B model is level with the best published systems. Sections \ref{sec:data} to \ref{sec:analysis} give the
details.

\section{Related work}

\paragraph{End-to-end document OCR.} Nougat~\citep{nougat}, GOT-OCR~2.0~\citep{got2024}, olmOCR~\citep{olmocr},
dots.ocr~\citep{dotsocr}, DeepSeek-OCR~\citep{deepseekocr} and PaddleOCR-VL~\citep{paddleocrvl} convert page images
directly into markup with a vision encoder and a text decoder. General vision-language models such as
Qwen2.5-VL~\citep{qwen25vl} also read documents. These systems are trained mostly on English and Chinese, and their
Arabic output often drops dots and diacritics or drifts into paraphrase.

\paragraph{Reinforcement learning for OCR.} The closest prior work to our \S\ref{sec:rl} is
olmOCR~2~\citep{olmocr2}, which applies GRPO~\citep{grpo} to a document model with the share of passed unit tests on
each page as the reward, and averages the weights of several runs. Its rollouts are whole-page readings scored at
page level, and it handles repetition at inference by raising the sampling temperature when a reading does not end.
We use the same family of algorithm but branch the rollouts inside a reading, at the token where the model's own
greedy reading starts to repeat.

\paragraph{Arabic OCR.} KITAB-Bench~\citep{kitab2025} collects 13 Arabic OCR datasets, from word crops and
handwriting (KHATT~\citep{khatt}) to book pages, and reports macro CER for commercial and open systems; the best
published result is Gemini-2.0-Flash at 0.13. AIN~\citep{ain2025} is a 7B Arabic multimodal model (0.20 on
KITAB-Bench). QARI-OCR~\citep{qari2025} fine-tunes a VLM for Arabic text with diacritics;
Qalam~\citep{qalam} and Arabic-Nougat~\citep{arabicnougat} are earlier encoder--decoder models for Arabic handwriting
and book pages. Baseer~\citep{baseer2025}
is a 3B document-to-Markdown model that introduced Misraj-DocOCR, 400 real Arabic document pages scored with
chrF~\citep{chrf} and TEDS~\citep{teds}; Misraj's later results table~\citep{misraj2026table} adds Baseer~v2 at
MARS 77.8. Neither Baseer's weights nor its scoring code was public when we checked in December 2026.

\paragraph{Labels under simulated damage.} Synthetic OCR data is usually degraded with its label held fixed. We know of no earlier work that removes a mark from the label when damage erases it, or that renders a
dot-swapped twin.

\section{Model}
\label{sec:model}

Nuqta starts from Qwen3.5~\citep{qwen35} at two sizes.\footnote{The release names, 0.8B and 4B, follow the names
of the base models. With the vision encoder and our inserted layers the models have 0.89B and 4.75B parameters.} Its decoder mixes linear-attention layers (Gated
DeltaNet~\citep{gateddeltanet}) with a minority of full-attention layers: 6 of 24 at 0.8B and 8 of 32 at 4B.
Reading a dense page means relating each letter and mark to text far away on the page, which full attention does
best, so we insert two extra full-attention layers into each decoder, after layers 11 and 23 (0.8B) and
after layers 15 and 31 (4B). The new layers are initialised as an exact identity (zero output projections), so the
pretrained model is unchanged at step~0, and they train at twice the decoder learning rate. In a short controlled pair of 0.8B runs that differ only in the inserted layers (1,250 steps each), the run with the layers made 23.7 letter
substitutions per 1,000 letters against 27.4 without (paired bootstrap 95\% CI of the difference $-4.3$ to $-3.2$),
a gap well outside the 0.15 that separates two seeds of one recipe (Table~\ref{tab:abl}); Appendix~\ref{app:extra} gives the
setup and the other measures.
Table~\ref{tab:arch} lists the two released models. We chose Qwen3.5 after a base-model comparison in which its tokenizer
handled Arabic and diacritics well; GLM-OCR, a dedicated OCR model we tried as an alternative base, read almost no Arabic before fine-tuning.

\begin{table}[h]
  \centering\small
  \caption{The two released models.}
  \label{tab:arch}
  \begin{tabular}{lcc}
    \toprule
    & Nuqta-OCR 0.8B & Nuqta-OCR 4B \\
    \midrule
    Parameters (vision encoder) & 0.89B (0.10B) & 4.75B (0.33B) \\
    Decoder layers (full attention, of which inserted) & 26 (8, 2) & 34 (10, 2) \\
    Hidden size & 1024 & 2560 \\
    Input & \multicolumn{2}{c}{images up to 2.4 megapixels; PDFs page by page} \\
    Output & \multicolumn{2}{c}{up to 8,192 tokens: text, or Markdown with HTML tables} \\
    Modes & \multicolumn{2}{c}{as written $\cdot$ without diacritics $\cdot$ Markdown $\cdot$ ID fields} \\
    \bottomrule
  \end{tabular}
\end{table}

\section{Data: labels that match the image}
\label{sec:data}

Our guiding rule is that a label must state exactly what the image shows. Every training page has a label
that is exact by construction or independently verified. In supervised training we did not use unverified readings
by any single automatic reader; the one exception in the whole pipeline is a set of 543 table pages read by our own
4B model and used in the last reinforcement-learning round of the 0.8B model (\S\ref{sec:rl}). 

We collected the data from public sources online and generated part of it synthetically. Table~\ref{tab:sources}
in Appendix~\ref{app:data} names the openly licensed sources we trained on, with their licences. The data comes
from 155 pools in five families (the appendix groups them into three by kind of image):
\begin{enumerate}
  \item \textbf{Rendered text}: books, encyclopedias and web text rendered with our own renderer
        (\S\ref{sec:render}) in many Arabic fonts, as lines and full pages, with simulated scan and camera damage.
  \item \textbf{Real print with its source text}: born-digital documents and PDF text layers (United Nations and
        WIPO documents, Hindawi Foundation books), official gazettes, and book scans aligned to the text they were
        typeset from or proofread against (Arabic Wikisource). These give real print with letter-exact labels and
        no hand transcription of our own.
  \item \textbf{Structured documents}: real and synthetic tables with HTML labels, forms, receipts, invoices,
        diagrams with block-ordered labels, and page layouts in Markdown.
  \item \textbf{IDs and passports}: real card and passport images from public Roboflow Universe projects (7,826
        under CC~BY~4.0, MIT or public-domain licences), the mock identity documents of
        MIDV-LAIT~\citep{midvlait}, and our own synthetic documents for 18 countries. Real-card labels were kept
        only where the MRZ check digits or two independent readings agreed.
  \item \textbf{Handwriting and photos}: manuscript and handwriting lines (the RASAM, BAYBARS, ISKANDAR, Agapet and
        Omar al-Saleh sets, and others collected online), handwritten pages, and real phone photos of documents.
\end{enumerate}
Where a real page had no exact source text, we read it with two different automatic readers and kept it only where
they agreed (for text: within 3\% letter CER; for tables: TEDS $\geq 0.9$ and cell CER $\leq 0.03$). The broad mix
holds about 1.6 million usable image--label pairs after exclusions. The final annealing mix (\S\ref{sec:sft}) draws
63\% of its samples from real print, 30\% from rendered pages and 7\% from handwriting; about half its samples ask
for as-written text, 40\% for Markdown and the rest for text without diacritics.

\subsection{Labels under simulated damage}
\label{sec:render}\label{sec:dots}

Image damage can break the match between a synthetic image and its label. Blur, low resolution, ink spread and JPEG
compression can erase a \emph{fatha} or merge two dots while the label still asserts them. We built two checks
against this (Fig.~\ref{fig:labels} in Appendix~\ref{app:labels}). Neither shows a measurable effect in short controlled runs
(\S\ref{sec:analysis}), so we describe them briefly and claim only that they keep labels honest at little cost.

\paragraph{Mark survival ledger.} Our renderer, built on HarfBuzz~\citep{harfbuzz}, records the glyph and bounding box
of every diacritic. After damage, each mark is tested for visibility: its contrast relative to the letters, its
signal-to-noise ratio, and whether it can still be told apart from the same text rendered with a different mark.
Marks that did not survive are deleted from the \emph{as-written} label, and marks that are only partly
recognisable are down-weighted in the loss. The ledger changes the label of 23 rendered lines in 1,000, about 0.2\%
of their marks.

\paragraph{Dot-survival check.} Each page is also rendered as a \emph{dot twin}, the same text with every dotted
letter swapped for its undotted partner (\ar{ذ}/\ar{د}, \ar{ز}/\ar{ر}, \ar{ش}/\ar{س}, \ldots). The difference
between the two clean renders is exactly the dot ink. Both renders pass through the same damage with the same
random seed, and the share of the dot-ink difference that survives, relative to how much the letters themselves
faded, is the page's dot survival. Pages below 0.35 are regenerated with gentler damage or dropped, which rejects
the first draw of 6.3\% of lines.

We built the dot check after finding that an early model confused \ar{ذ}/\ar{د}, \ar{ز}/\ar{ر}, \ar{ت}/\ar{ن} and
\ar{ب}/\ar{ي} far more often than dots.mocr, an open OCR model of the dots.ocr family~\citep{dotsocr}. On the same pages of six internal held-out sets of real book and document pages (no benchmark images), 82--91\% of these confusions were made by our model alone. We suspected labels that kept dots the damage had erased. At the
same time we moved training from 1.2 to 2.4 megapixels, and the evidence credits that change. Reading dots is mostly a matter of input size (\S\ref{sec:analysis}).

\subsection{Faithful vocalization}
\label{sec:faithful}

\begin{figure}[t]
  \centering
  \includegraphics[width=\linewidth]{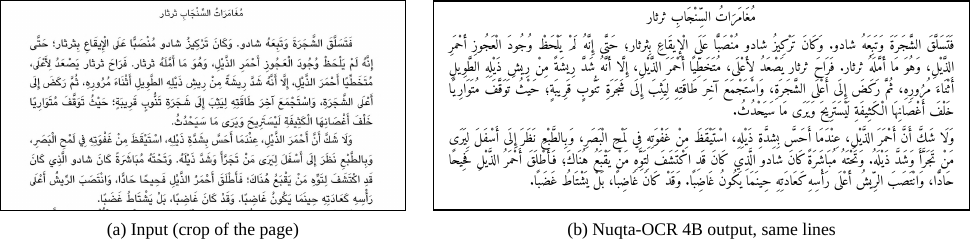}
  \caption{Faithful vocalization on a real book page (Hindawi, CC~BY~4.0), read by Nuqta-OCR 4B. Every printed
  diacritic is copied and the unvocalized names are left bare. More examples in Appendix~\ref{app:examples}.}
  \label{fig:book}
\end{figure}

Two data choices teach the model to copy the printed marks (Fig.~\ref{fig:book}). The first is \emph{counterfactual twins}. We render the same sentence with the different vocalizations that the language allows
(\ar{عِلْم / عَلَم}), and we render vocalized text with its marks removed, so that the language prior cannot decide the
answer.
The second is a label audit. We found that on about 1,000 training pages of one book from Arabic Wikisource, editors had
pasted fully vocalized Quran text over quotations that the scan printed bare. A model trained on these pages
recited such quotations with full marks where the print was bare; after we corrected the labels to match the print
and annealed on the corrected data, it no longer did (\S\ref{sec:analysis}).
We hold every source to one convention: page headers and numbers are transcribed, tables are HTML, each character has
one code point, and blank or pure-noise images have an empty answer.

\subsection{Tables in drawn order}
\label{sec:tables}

Arabic documents contain both right-to-left tables and left-to-right ones (for example key--value tables laid out
by web templates). We label every table in the order its columns are drawn. An analysis of Misraj-DocOCR showed that
our model wrote the rightmost column first on 93\% of held-out left-to-right tables, which cost about 11 TEDS points;
the cause was that our bidirectional table pool had never entered the supervised mix. Adding synthetic tables
rendered in both directions, labelled in drawn order, fixed it (Table~\ref{tab:beyond}).

\FloatBarrier
\section{Training}
\label{sec:training}

\subsection{Supervised training}
\label{sec:sft}

Both models are trained end to end (vision encoder included) with AdamW 8-bit, at most 2.4 megapixels per image and
8,192 tokens per sample, with a warmup-stable-decay schedule~\citep{minicpm} whose last 25\% decays to zero. When
the decay begins, the data switches to a curated \emph{annealing mix} of the cleanest pools: verified real pages,
tables, IDs, layouts and diagrams. Table~\ref{tab:train} gives the settings. The 0.8B model sees 640,000 samples
(40,000 steps of 16) and the 4B model 1.28 million (20,000 steps of 64). On RTX PRO 6000 GPUs the supervised runs
behind the released models took 53 GPU-hours of wall-clock time (training at about 4.6 seconds per step, plus data loading and periodic evaluation) for the 0.8B broad phase and 13--14 for each run of its annealing phase,
and 364 plus 92 GPU-hours for the 4B model, whose annealing phase was run again on the final data.

The token loss is reweighted for what matters in Arabic OCR: tokens that contain a diacritic are weighted 2.0, the
first token after an Arabic letter (where ``mark or no mark'' is decided) 1.5, and the end-of-answer token 3.0, which
teaches the model to stop exactly when the page ends. Against repetition we add an n-gram unlikelihood
term~\citep{unlikelihood} (weight 0.5) and, following Nougat~\citep{nougat}, replace 5\% of answer input tokens with
random tokens while keeping the targets. Images are rescaled to random text sizes (40\% of samples, never below the
size at which diacritics stay legible), rotated by a multiple of 90$^\circ$ (3\%), and re-shot as phone photos
(per pool).

\begin{table}[h]
  \centering\small
  \caption{Supervised training settings.}
  \label{tab:train}
  \begin{tabular}{lcc}
    \toprule
    & 0.8B & 4B \\
    \midrule
    Steps (annealing from) & 40,000 (30,000) & 20,000 (15,000) \\
    Effective batch & 16 & 64 (4 GPUs) \\
    Peak LR, decoder / vision encoder & $2\times10^{-5}$ / $2\times10^{-6}$ & $1\times10^{-5}$ / $1\times10^{-6}$ \\
    Inserted layers' LR & \multicolumn{2}{c}{$2\times$ decoder LR} \\
    Loss weights: diacritic / decision / end & \multicolumn{2}{c}{2.0 / 1.5 / 3.0} \\
    Unlikelihood / input-token noise & \multicolumn{2}{c}{0.5 / 5\%} \\
    Hardware & 1$\times$ RTX PRO 6000 (96 GB) & 4$\times$ RTX PRO 6000 \\
    \bottomrule
  \end{tabular}
\end{table}

\subsection{Loop-targeted reinforcement learning}
\label{sec:rl}

After supervised training, the 0.8B model still ran away into repetition on some dense pages. A reading that loops
until the token limit is the costliest failure in a page-level metric. Plain page-level GRPO~\citep{grpo} did not
help. Its rollouts were sampled at temperature 1.0, where loops come from sampling noise and differ from the greedy loops we ship,
and a page-level advantage spread over thousands of tokens gives the one decision that starts a loop almost no
credit.

\begin{figure}[t]
  \centering
  \includegraphics[width=\linewidth]{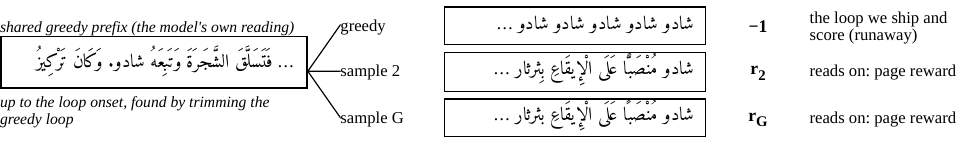}
  \caption{Loop-targeted RL (schematic). A group shares the model's own greedy reading up to the loop onset; the
  greedy continuation, which loops, scores $-1$, and sampled continuations that read on score their page reward. The
  advantage therefore lands on the decision that starts the loop, not on thousands of correct tokens before it.}
  \label{fig:rl}
\end{figure}

We therefore branch the rollouts at the loop (Fig.~\ref{fig:rl}). We read loop-prone training pages greedily, at the evaluation
settings, re-shot as phone photos so that they look unfamiliar. Where the reading loops, we find the onset (the
first character where the reading and its loop-trimmed version differ, backed off to a word boundary). Every group
then shares the model's own greedy prefix up to the onset and differs only from the decision point on: the greedy
continuation (the loop) against sampled continuations that read on. Pages that do not loop are mixed in as replay
with full readings, so the update also sees ordinary pages. We train with token-level PPO, DAPO's
clip-higher~\citep{dapo} and a KL penalty to the initial model, with loss only on continuation tokens.

Appendix~\ref{app:rl} gives the settings and the reward. The reward scores letters and printed marks, penalises
invented marks and repetition, and puts a runaway reading below any real one. In the last round the 0.8B model also
learned tables from the 4B model's readings of 543 real document pages; these labels are unverified readings by a
single model, the exception noted in \S\ref{sec:data}.

\section{Inference}
\label{sec:inference}

\paragraph{The page rule.} The model was trained at 2.4 megapixels, and diacritics need text about 36 pixels tall
or more. Many real inputs are much smaller: KITAB-Bench's Hindawi set consists of 612$\times$792-pixel page renders
with text about 10 pixels tall. The library therefore enlarges any \emph{page-shaped} image (aspect ratio at most 2,
short side at least 450 pixels) to 2.4 megapixels, and leaves line and word crops at their size. A flat minimum
image size is harmful. Enlarging every input lowered accuracy on word crops and scene text (KITAB Adab CER 0.269 to
0.515, EvArEST 0.160 to 0.507 in an intermediate checkpoint). We validated the rule on internal page sets before adopting it (on its relation to the benchmarks, see \S\ref{sec:eval}): CER on held-out handwritten pages fell from 0.359 to
0.213 and on real document photos from 0.252 to 0.242, with other sets unchanged.

\paragraph{Loop guard.} If a reading repeats itself, the library re-reads the page at its native size and trims any
repetition that remains, and reports this to the caller. All published benchmark numbers are computed \emph{without}
the loop guard. The raw output is scored, and a runaway counts in full.

\paragraph{Decoding.} Greedy decoding, no repetition penalty, thinking disabled.

\FloatBarrier
\section{Evaluation}
\label{sec:eval}

\paragraph{Benchmarks and protocol.} \emph{KITAB-Bench} (OCR track): 13 datasets, 3,760 images, macro CER over
datasets, scored with KITAB-Bench's own code copied unchanged. \emph{Misraj-DocOCR}: 400 real document pages, scored
with KITAB-Bench's metrics and the output standardisation described in Section~7.1 of the Baseer paper~\citep{baseer2025}, since Misraj
published no scoring code; tables are scored only by TEDS, text by CER, WER, BLEU and chrF, and
$\text{MARS}=(\text{chrF}+\text{TEDS})/2$. Both benchmarks remove diacritics before scoring. The text reports one input setting, \emph{images as given} (each image unchanged, capped at 2.4\,MP). The tables also give the \emph{recommended input size} (the page rule of \S\ref{sec:inference}; on KITAB-Bench it changes only Hindawi), which \S\ref{sec:analysis} discusses. Competitor numbers are the published
ones~\citep{kitab2025,baseer2025,misraj2026table}. In December 2026 we found no other published result below 0.13 on
the KITAB-Bench OCR track or above MARS 77.8 on Misraj-DocOCR.

\paragraph{Use of the test sets during development.} Our benchmark numbers are development numbers in part, and
optimistic by an amount we cannot measure. Neither benchmark has a public development split, and we did not hold one
out. Six decisions used benchmark test data:
\begin{enumerate}[leftmargin=1.6em]
  \item The thresholds of the page rule were chosen by simulating it on saved runs of both benchmarks, then checked
        on internal sets of 100 pages each (\S\ref{sec:inference}). This is the clearest case, and the reason the
        text reports images as given.
  \item The checkpoint kept after each RL round, and each released checkpoint, was chosen on its KITAB-Bench and
        Misraj-DocOCR scores.
  \item The left-to-right table problem (\S\ref{sec:tables}) was diagnosed on Misraj-DocOCR pages.
  \item A pool of ruled contents pages labelled as tables was added after we saw that Misraj-DocOCR scores such
        pages as tables.
  \item The 4B RL checkpoint was rejected partly on Misraj-DocOCR TEDS (\S\ref{sec:analysis}).
  \item Our 380-page development panel (\S\ref{sec:analysis}) contains 60 Misraj-DocOCR pages and 20 KITAB-Bench
        KHATT lines.
\end{enumerate}
The fixes in items 3 and 4 were made with synthetic and other pages, not benchmark pages, and the dot-confusion
analysis (\S\ref{sec:dots}) used internal pages only.

\begin{table}[t]
  \centering\small
  \caption{KITAB-Bench OCR track, macro CER over 13 datasets (lower is better). 95\% confidence intervals from 2,000
  bootstrap resamples of pages within each dataset. Other rows as published, without intervals.}
  \label{tab:kitab}
  \begin{tabular}{llcc}
    \toprule
    Model & Size & CER & 95\% CI \\
    \midrule
    \textbf{Nuqta-OCR 4B}, images as given & 4.75B & 0.111 & 0.105--0.118 \\
    Nuqta-OCR 4B, recommended input size & 4.75B & \best{0.106} & 0.101--0.112 \\
    \textbf{Nuqta-OCR 0.8B}, images as given & 0.89B & 0.132 & 0.127--0.139 \\
    Nuqta-OCR 0.8B, recommended input size & 0.89B & 0.117 & 0.112--0.122 \\
    \midrule
    Gemini-2.0-Flash & closed & 0.13 & -- \\
    AIN-7B & 7B & 0.20 & -- \\
    GPT-4o & closed & 0.31 & -- \\
    Qwen2.5-VL & 7B & 0.49$^\ddagger$ & -- \\
    Tesseract & -- & 0.54 & -- \\
    EasyOCR & -- & 0.58 & -- \\
    \bottomrule
  \end{tabular}\\[2pt]
  \footnotesize $^\ddagger$From the KITAB-Bench repository~\citep{kitabreadme}; the paper's summary table prints 1.20
  for this model.
\end{table}

\begin{table}[t]
  \centering\small
  \setlength{\tabcolsep}{4.5pt}
  \caption{Misraj-DocOCR, 400 pages. Nuqta rows give both input settings; other rows are Misraj's published
  numbers, without intervals. Best in each column in bold, among images-as-given and published rows.}
  \label{tab:misraj}
  \resizebox{\linewidth}{!}{%
  \begin{tabular}{llccccccc}
    \toprule
    Model & Size & CER$\downarrow$ & WER$\downarrow$ & BLEU$\uparrow$ & chrF$\uparrow$ & TEDS$\uparrow$ & MARS$\uparrow$ & MARS 95\% CI \\
    \midrule
    \textbf{Nuqta-OCR 4B}, as given & 4.75B & 0.161 & 0.352 & 67.6 & 87.6 & \best{74.4} & \best{81.0} & 77.4--84.6 \\
    Nuqta-OCR 4B, recommended size & 4.75B & 0.121 & 0.246 & 68.4 & 89.4 & 76.1 & 82.8 & 79.3--86.3 \\
    Baseer v2 & n/s & \best{0.12} & \best{0.19} & 76.3 & 88.9 & 67 & 77.8 & -- \\
    Baseer & 3B & 0.53$^\dagger$ & 0.25 & -- & 87.8 & 66 & 76.9 & -- \\
    \textbf{Nuqta-OCR 0.8B}, as given & 0.89B & 0.141 & 0.260 & 61.3 & 85.7 & 66.9 & 76.3 & 72.3--80.4 \\
    Nuqta-OCR 0.8B, recommended size & 0.89B & 0.130 & 0.241 & 63.6 & 87.4 & 66.8 & 77.1 & 73.1--81.0 \\
    Gemini-2.5-Pro & closed & 0.31 & 0.37 & \best{77.9} & \best{89.6} & 52 & 70.8 & -- \\
    Azure Doc.\ Intelligence & closed & 0.27 & 0.44 & 62.0 & 82.5 & 42 & 62.2 & -- \\
    dots.ocr & 3B & 0.40 & 0.50 & 58.2 & 78.4 & 40 & 59.2 & -- \\
    GPT-5 & closed & 0.62 & 0.86 & 40.7 & 61.6 & 48 & 54.8 & -- \\
    Mistral OCR & closed & 0.42 & 0.49 & 52.4 & 71.8 & 17 & 44.4 & -- \\
    QARI & -- & 0.64 & 0.76 & 38.6 & 64.5 & 21 & 42.8 & -- \\
    \bottomrule
  \end{tabular}}\\[2pt]
  \footnotesize TEDS 95\% intervals at the recommended size: 69.4--82.2 (4B) and 59.2--74.0 (0.8B), on 59 table pages.
  \footnotesize $^\dagger$As printed in the Baseer paper; higher than its own WER, so probably computed with
  different text cleanup. We make no CER comparison with Baseer. The Baseer~v2 row is as Misraj printed it; its chrF
  and TEDS average to 78.0, not 77.8.
\end{table}

\paragraph{Results.} The 4B model is ahead of every published result on KITAB-Bench, and the 0.8B model is level
with the best one (Table~\ref{tab:kitab}, Fig.~\ref{fig:bench}). The 4B's interval lies entirely below
Gemini-2.0-Flash's 0.13, and the 0.8B's contains it.

On Misraj-DocOCR the 4B model has the best MARS and TEDS (Table~\ref{tab:misraj}). Baseer~v2 has the lowest CER and
WER, and Gemini-2.5-Pro the best BLEU and chrF. Baseer~v2's 77.8 lies on the lower edge of the 4B's MARS interval,
and TEDS rests on 59 table pages and moves by several points between comparable models, so the lead is not a wide one.

The 0.8B model is tied with Baseer and Baseer~v2. The gaps (0.6 and 1.5 MARS) are inside its bootstrap interval and
no larger than our scorer's offset (see the scorer check below).

The 4B model's text is no worse than the 0.8B's, although its CER and WER are (0.161 and 0.352 against 0.141 and
0.260). Three runaway readings cause this. With them clipped the 4B scores 0.126 and 0.260, and its median page CER
is 0.047 against 0.057. Its lead comes from tables.

\begin{figure}[t]
  \centering
  \includegraphics[width=\linewidth]{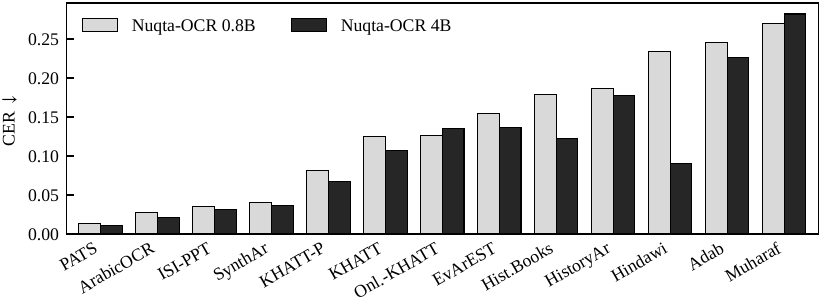}
  \caption{KITAB-Bench CER per dataset, images as given. Hindawi's small page renders are read far better at the
  recommended input size (0.033 and 0.029; Fig.~\ref{fig:inputsize}).}
  \label{fig:subsets}
\end{figure}

By dataset, printed text is nearly solved, while manuscripts and poetry word crops remain hard
(Fig.~\ref{fig:subsets}): CER is 0.01--0.04 on print, 0.27--0.28 on Muharaf and 0.23--0.25 on Adab. The 4B model is
better on 11 of 13 datasets; on Muharaf and Online-KHATT the 0.8B model is slightly ahead.

\paragraph{Beyond the benchmarks.} Table~\ref{tab:beyond} reports what the benchmarks do not score. On text
printed without diacritics the 0.8B model invents 0.08 marks per 100 letters and the 4B model 0.16; the 0.8B model had
the reinforcement-learning rounds whose reward penalises invented marks, and the 4B model did not. Diacritic F1 on
our 60 vocalized book pages is at its ceiling (0.997 and 0.996, and 0.995 to 0.997 for every checkpoint in
Table~\ref{tab:stages}), so it cannot separate models; a harder set of 500 rendered lines is described in
Appendix~\ref{app:extra}, and the public-reference scores below are the stronger test.

\paragraph{Marks and dots on public references.} The sets above are our own, so we also scored marks on public
data. Both benchmarks strip diacritics before scoring, but the references of three of their sets keep the printed
marks: KITAB-Bench's Hindawi pages (5 marks per 100 letters) and SynthesizeAR lines (53), and Misraj-DocOCR (2).
Table~\ref{tab:public} scores our saved benchmark readings against these references with the marks kept, next to
dots.mocr and, on lines, QARI-OCR, each with its published prompt.

Our models copy marks more faithfully than both. On Misraj-DocOCR, diacritic F1 is 0.88 and 0.89 against 0.78 for
dots.mocr (paired bootstrap 95\% CI of the difference $+0.06$ to $+0.15$ for the 0.8B), and both models add and
miss about 0.14 marks per 100 letters. On the fully vocalized SynthesizeAR lines F1 is 0.93 and 0.92 against 0.78
and 0.72, and the other two systems write 15 to 16 marks per 100 letters that are not in the reference where ours
write 2 to 3. F1 on these sets is well below the 0.997 of our own vocalized book pages. We have not traced the
gap; Hindawi and Misraj-DocOCR are sparsely vocalized, so each extra mark costs more precision there.

On Misraj-DocOCR the two models confuse 4.0 and 3.3 dotted letters per 1,000, level with
dots.mocr at 3.9 (the paired intervals of both differences contain zero). On Hindawi's small renders as given, the
0.8B model is worse than dots.mocr (14.1 against 9.5) and the 4B model is level with it; \S\ref{sec:analysis}
shows what enlarging the page does. We enlarged pages only for our own models, so the enlarged rows compare each
model with itself; a larger input may well help dots.mocr too, and we make no claim that the gain is specific to
ours. These are benchmark test sets, so the caveats above apply, but their marks
were never part of a benchmark score.

\begin{table}[t]
  \centering\small
  \caption{Marks and dots scored against public references that keep the printed diacritics. Extra and missed marks
  are per 100 letters, dot confusions per 1,000 letters, with bootstrap 95\% intervals in brackets. Runaway readings
  are left out (at most 4 per row). Dot confusions include a final \ar{ي} written without its dots and \ar{ة}
  written as \ar{ه}, which some references spell differently from the print; without them every row falls by 0.4 to
  2.6 and the comparisons in the text stand.}
  \label{tab:public}
  \begin{tabular}{llcccc}
    \toprule
    Set & Reader & Diacritic F1 $\uparrow$ & Extra $\downarrow$ & Missed $\downarrow$ & Dot confusions $\downarrow$ \\
    \midrule
    KITAB Hindawi, as given & 0.8B & 0.486 (0.395--0.568) & 2.43 & 1.07 & 14.1 (12.8--15.5) \\
    (200 pages, text about 10\,px tall) & 4B & 0.645 (0.570--0.716) & 2.12 & 0.80 & 9.0 (7.8--10.2) \\
     & dots.mocr & 0.561 (0.475--0.620) & 1.64 & 1.54 & 9.5 (8.3--10.6) \\
    \addlinespace
    KITAB Hindawi, enlarged to 2.4\,MP & 0.8B & 0.890 (0.864--0.912) & 0.31 & 0.52 & 3.8 (3.1--4.7) \\
     & 4B & 0.895 (0.869--0.915) & 0.48 & 0.36 & 3.0 (2.4--3.6) \\
    \addlinespace
    Misraj-DocOCR, as given & 0.8B & 0.881 (0.851--0.903) & 0.15 & 0.13 & 4.0 (3.5--4.6) \\
    (400 pages) & 4B & 0.890 (0.861--0.912) & 0.14 & 0.14 & 3.3 (2.8--4.0) \\
     & dots.mocr & 0.783 (0.720--0.830) & 0.25 & 0.26 & 3.9 (3.1--4.9) \\
    \addlinespace
    KITAB SynthesizeAR & 0.8B & 0.925 (0.913--0.936) & 2.35 & 3.77 & 9.1 (7.4--11.1) \\
    (500 lines) & 4B & 0.921 (0.911--0.932) & 2.81 & 3.71 & 7.7 (5.9--9.8) \\
     & dots.mocr & 0.782 (0.771--0.793) & 15.89 & 4.60 & 9.7 (7.8--11.5) \\
     & QARI-OCR & 0.721 (0.706--0.734) & 15.10 & 8.64 & 16.1 (14.0--18.3) \\
    \bottomrule
  \end{tabular}
\end{table}

\begin{table}[t]
  \centering\small
  \caption{Behaviour beyond the benchmarks (our own held-out sets). $n$ is the size of each set. The ID and
  passport rows use only held-out documents whose numbers appear in no training pool: 103 of 120 cards and 21 of 39
  passports. The passport subset is small (rates move in steps of about five points), so these rows are indicative
  only.}
  \label{tab:beyond}
  \begin{tabular}{lcc}
    \toprule
    & 0.8B & 4B \\
    \midrule
    Invented diacritics per 100 letters $\downarrow$, the 147 bare-text pages among 193 from 154 books & 0.08 & 0.16 \\
    Diacritic F1 / error rate, vocalized book pages, Markdown mode ($n=60$) & 0.997 / 0.004 & 0.996 / 0.006 \\
    Diacritic F1, rendered lines with full, partial, no or wrong marks ($n=500$) & 0.961 & 0.955 \\
    Table column order right, left-to-right ($n=58$) / right-to-left ($n=55$) & 95\% / 96\% & 98\% / 98\% \\
    Diagrams read intact and in reading order (172 KITAB diagrams, 1,185 nodes) & 87.3\% & 90.9\% \\
    Real ID cards, fields correct ($n=103$) & 79.2\% & 85.7\% \\
    Real passports, fields correct / MRZ valid ($n=21$) & 84.9\% / 85.7\% & 87.2\% / 85.7\% \\
    Training ID numbers reproduced on other cards (privacy) & 0 of 633 & 0 of 634 \\
    \bottomrule
  \end{tabular}
\end{table}

\paragraph{Benchmark images in our training data.} We built no pool from
benchmark files. KITAB-Bench, however, assembles several of its sets from public collections, and data collected
independently from the same collections can contain the same source image. To find such cases we hashed every
benchmark image and the 2.0 million images of our 155 pools with two gradient hashes (256 and 1,024 bits); two
images count as the same when both hashes agree and the aspect ratios match. This needs no text, so it covers line
and word crops.

The search found the source image of 468 of the 4,160 benchmark images in our pools. Exclusion lists that we had
built before training, by matching pool labels against benchmark text, had already removed 443 of them, all
source images of the benchmark's handwriting sets (KHATT lines, KHATT paragraphs and Muharaf). The other
25 stayed in the broad-phase mix, each drawn about once, and none of the 468 was in the annealing mixes. These 25
are the source images of 15 of the 200 Muharaf lines and of the 10 HistoricalBooks pages. Eight further matches at
the edge of the thresholds are look-alikes. We inspected each pair, and each is a mostly white page next to a
different mostly white page.

The overlap does not help our numbers. Scored without the 25 images, the macro CER moves from 0.111 to 0.110 for
the 4B and from 0.132 to 0.129 for the 0.8B (HistoricalBooks then has no image left, so this is over 12 datasets).
Both sets are ones we read worse than our average, so leaving them out altogether would flatter us. The macro CER
over the other 11 datasets is 0.094 and 0.116. We keep all images in the published numbers, as the benchmark
defines them.

\paragraph{A set we had never used.} Because we made development decisions on both benchmarks, we also read one
public Arabic set that played no part in development: the Arabic subset of the multilingual track of
CC-OCR~\citep{ccocr}, 150 images, of which 140 are photos of signs and other scene text and 10 are documents. We ran
it once, after every other number in this report was fixed, with our as-written prompt and raw decoding, and report
what came out. With CC-OCR's released scorer, which scores Arabic as a character-level F1 averaged over images, the
0.8B model scores 80.1 and the 4B 82.9. The CC-OCR paper
reports 85.7 for Gemini-1.5-Pro, 72.3 for GPT-4o, 68.5 for Qwen2-VL-72B and 65.3 for Claude-3.5-Sonnet. Its text
describes words as the unit for Arabic while its code uses characters; at word level our models score 53.2 and 57.1.
Scene text is not what we built these models for, and the 4B model ran away on 4 of the 150 images, where the 0.8B
ran away on none. So on a set we never tuned on, both models are behind the best general model. Because 140 of the 150 images are scene text, this shows how the models behave outside their domain more than it measures how optimistic our document numbers are.

\paragraph{Scorer check.} Because Misraj's scorer is not public, we checked ours against a row Misraj did publish.
We ran Qwen3-VL-8B-Instruct on all 400 pages with a plain Markdown prompt and scored it with our code: chrF 54.7,
TEDS 50.3, MARS 52.5, against Misraj's 54.5, 49 and 51.8. Our scorer is therefore higher than Misraj's on this row
by 0.2 chrF, 1.3 TEDS and 0.7 MARS, an offset in our favour. This is one weak model near MARS 52, so it does not
establish that the two scorers agree near MARS 80, and differences of about a point between our rows and Misraj's
should be read as ties. The 4B model's lead over Baseer~v2 with images as given, 3.2 MARS, is larger than this offset. Our exact
predictions for every Nuqta number are public so that anyone,
including Misraj, can score them with their own code.

\section{Analysis: what made the difference}
\label{sec:analysis}

\begin{figure}[t]
  \centering
  \includegraphics[width=\linewidth]{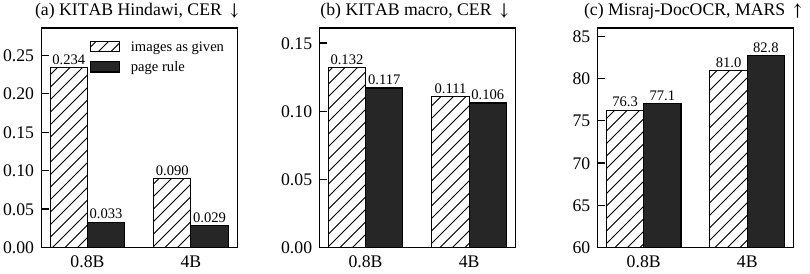}
  \caption{The page rule (enlarge page-shaped images to the 2.4\,MP training size; leave crops as they are), same
  weights. Hatched bars: images as given.}
  \label{fig:inputsize}
\end{figure}

\paragraph{Effect of input size.} Fig.~\ref{fig:inputsize} shows the page rule on unchanged weights. On
Hindawi's small renders, the 0.8B model's CER falls from 0.234 to 0.033, and the 4B's from 0.090 to 0.029. The
larger model is more robust to small inputs, but both read best at the resolution they were trained at. On
Misraj-DocOCR, where 253 of 400 pages are enlarged, MARS rises by 0.8 and 1.8 points. With the rule the two models score 0.117 and 0.106 on KITAB-Bench and 77.1 and 82.8 MARS on Misraj-DocOCR (Tables~\ref{tab:kitab} and \ref{tab:misraj}); because we chose the rule after seeing benchmark results (\S\ref{sec:eval}), we do not rest any comparison on these numbers.

\paragraph{Dots are mostly a matter of input size.} The clearest evidence is on public data with unchanged
weights. Scored against Hindawi's own references (Table~\ref{tab:public}), enlarging the page cuts confusions
between letters that differ only in their dots from 14.1 to 3.8 per 1,000 letters for the 0.8B model (paired
bootstrap 95\% CI of the difference $-11.5$ to $-9.1$) and from 9.0 to 3.0 for the 4B ($-7.0$ to $-5.2$). Diacritic
F1 rises from 0.486 to 0.890 and from 0.645 to 0.895. Only the size of the input differs between these rows.

An older comparison of checkpoints across our training history points the same way (Appendix~\ref{app:extra},
Table~\ref{tab:dotconf}).

The released models do not read dots better than a strong general reader everywhere. On two held-out book sets they
are below dots.mocr (0.6 to 1.2 confusions per 1,000 letters against 1.5 to 1.9); on Misraj-DocOCR they are level
with it (Table~\ref{tab:public}).

\paragraph{Label audit and clean annealing.} Before the audit, both models wrote full
vocalization on Quran quotations that were printed bare, which is what about 1,000 mislabelled training pages
showed them (\S\ref{sec:faithful}). The stage table below shows the drop once the corrected pages were in the mix.
The corrected pages, a larger share of real print and a lower learning rate all arrive in that stage, so we credit
the stage and cannot isolate the audit.

\paragraph{Short controlled runs.} Of the four pieces we could switch off, only the twins show an effect
(Table~\ref{tab:abl}). We trained the 0.8B base model for 1,250 steps on the broad mix with everything on, twice
with different seeds, and once more with each piece off: the ledger (labels keep every mark of the source text), the
twins (rendered lines with partial, absent or wrong marks are dropped), and the extra weight on the token after
each letter (1.0 instead of 1.5; the end-token weight stays). For the dot check we regenerated the rendered-line
pool with and without it and trained one run on each, which makes seven runs in all.

Without the twins the model writes 23.2 marks per 100 letters that are not on the rendered line, against 6.4 with
them, and diacritic F1 on those lines falls by 0.15, from 0.84 to 0.69. On real book pages printed bare the twins make no
measurable difference. In a short run, then, they teach the model to read marks that disagree with the words, not
yet to leave bare print bare.

The other three switches are nulls. The second-seed row is the yardstick. The intervals cover the sampling of
pages, not the variation between runs, and for two runs that differ only in their seed they already exclude zero in
two columns. The two gaps in invented marks whose intervals exclude zero (no ledger, plain loss weight) point the
wrong way for the piece removed and are similar in size to the gap to the third run with everything on (the
dot-check pair's first row, $-1.0$), so we read them as variation between runs. The two checks also change little:
0.2\% of marks and 6.3\% of first draws (\S\ref{sec:render}).

These runs can show only large effects. They are far from the released models (about 23 letter substitutions per
1,000 letters and 8 invented marks per 100 on bare pages), each is a single run, and the released models are
single runs too. A full-length run might still show an effect for the ledger, the dot check or the loss weight; we
claim a measured one for the twins and the inserted layers only. Model size also mattered (see below), so we do not
claim that labels mattered more than scale.

\begin{table}[t]
  \centering\small
  \setlength{\tabcolsep}{4pt}
  \caption{Short controlled runs (0.8B, 1,250 steps). The first row gives the baseline's values; the other rows give
  the difference from their reference run on the same pages, with the paired bootstrap 95\% interval. Invented
  marks: per 100 letters on bare-text book pages. Substitutions and dot confusions: per 1,000 letters on pages
  where neither run looped. Marks not on the line and diacritic F1: on the 500 rendered lines of
  Appendix~\ref{app:extra}, per 100 letters for the marks.}
  \label{tab:abl}
  \resizebox{\linewidth}{!}{%
  \begin{tabular}{lccccc}
    \toprule
    Run & Invented marks & Letter substitutions & Dot confusions & Marks not on the line & Diacritic F1 \\
    \midrule
    Everything on (baseline) & 8.8 & 23.8 & 9.5 & 6.4 & 0.837 \\
    \midrule
    \multicolumn{6}{@{}l}{\textit{Difference from the baseline}} \\
    Second seed & $-0.1$ ($-1.4$, $+1.1$) & $-0.2$ ($-0.6$, $+0.3$) & $-0.2$ ($-0.4$, $+0.1$) & $-0.7$ ($-1.3$, $-0.2$) & $+0.010$ ($+0.002$, $+0.018$) \\
    No twins & $-1.0$ ($-2.2$, $-0.0$) & $-0.2$ ($-0.6$, $+0.2$) & $-0.1$ ($-0.3$, $+0.1$) & $\mathbf{+16.8}$ ($+14.6$, $+19.3$) & $\mathbf{-0.146}$ ($-0.173$, $-0.122$) \\
    No ledger & $-1.4$ ($-2.9$, $-0.1$) & $+0.2$ ($-0.4$, $+1.0$) & $-0.1$ ($-0.3$, $+0.1$) & $-0.6$ ($-1.1$, $-0.2$) & $+0.001$ ($-0.009$, $+0.010$) \\
    Plain loss weight & $-1.5$ ($-3.3$, $-0.1$) & $-0.0$ ($-0.5$, $+0.4$) & $+0.0$ ($-0.2$, $+0.2$) & $+0.4$ ($+0.0$, $+0.8$) & $-0.002$ ($-0.009$, $+0.005$) \\
    Regenerated pool, dot check on & $-1.0$ ($-2.4$, $+0.1$) & $-0.1$ ($-0.5$, $+0.3$) & $+0.0$ ($-0.2$, $+0.2$) & $-0.3$ ($-0.9$, $+0.2$) & $+0.003$ ($-0.006$, $+0.013$) \\
    \midrule
    \multicolumn{6}{@{}l}{\textit{Difference from the run above}} \\
    Regenerated pool, dot check off & $+0.1$ ($-0.4$, $+0.6$) & $-0.1$ ($-0.6$, $+0.3$) & $+0.0$ ($-0.1$, $+0.2$) & $-0.1$ ($-0.6$, $+0.4$) & $-0.006$ ($-0.016$, $+0.003$) \\
    \bottomrule
  \end{tabular}}
\end{table}

\paragraph{Training stages.} Table~\ref{tab:stages} reads the benchmarks and our two diacritic sets with the
checkpoint at the end of each training stage, with the same raw decoding and no loop guard. Faithfulness arrives in the annealing stage. At the end of the broad phase both models add 8 to 10
marks per 100 letters to text printed bare, and after annealing 0.13 to 0.16. The mark survival ledger was already in the broad-phase data, so it does not explain this drop. The broad
phase was trained before the label audit of \S\ref{sec:faithful}; the annealing mix carries the corrected pages and
a larger share of real print (Appendix~\ref{app:data}), and the learning rate falls at the same time. We can place the gain in this stage but cannot name a single cause for it. The 0.8B model's benchmark gain from RL is the removal of loops. Annealing leaves 34 runaway readings on KITAB-Bench
and a macro CER of 0.303; with those readings clipped the CER is 0.144, and the released model, with no runaway,
scores 0.132. The 4B model hardly loops even before annealing (2 runaways), which is why it could be
released without RL.

\begin{table}[t]
  \centering\small
  \caption{The checkpoint at the end of each training stage, images as given, raw decoding. Runaway readings in
  brackets (of 3,760 KITAB-Bench images and 400 Misraj-DocOCR pages). The 0.8B annealing row is one of the two
  annealing runs behind the released model. Invented marks are per 100 letters on the bare-text pages; diacritic
  F1 is on the 60 vocalized pages in Markdown mode.}
  \label{tab:stages}
  \begin{tabular}{llcccc}
    \toprule
    Model & Checkpoint & KITAB CER $\downarrow$ & Misraj MARS $\uparrow$ & Invented $\downarrow$ & Diacritic F1 $\uparrow$ \\
    \midrule
    0.8B & End of broad phase & 0.757 (50) & 62.9 (24) & 7.95 & 0.996 \\
         & After annealing & 0.303 (34) & 71.8 (12) & 0.13 & 0.997 \\
         & After RL (released) & 0.132 (0) & 76.3 (1) & 0.08 & 0.997 \\
    \midrule
    4B & End of broad phase & 0.142 (2) & 74.1 (10) & 10.38 & 0.995 \\
       & After annealing (released) & 0.111 (1) & 81.0 (3) & 0.16 & 0.996 \\
    \bottomrule
  \end{tabular}
\end{table}

\paragraph{Effect of reinforcement learning.} Our development panel is 380 fixed pages from ten sets: internal
tables, book pages, document photos and handwriting, plus 60 Misraj-DocOCR pages and 20 KITAB-Bench KHATT lines. A
reading is a runaway when it is longer than twice its reference plus 20 characters. The first round of loop-targeted
RL that we kept, on an earlier annealing run than the released one, cut runaways on this panel from 16 to 3 and
Misraj-DocOCR CER from 0.236 to 0.175, while faithfulness was kept (invented marks on bare Quran quotations 0.11 to
0.08 per 100 letters). Read with the same decoding and no loop guard, the checkpoint before the released one has 4 runaways on the
380 pages of the panel and the released checkpoint has 2 (one handwritten page and one Misraj-DocOCR page). On KITAB-Bench, none of the 3,760 images runs away for the released 0.8B model; the 4B
model, which had no RL, has one runaway with images as given. But RL could not teach left-to-right table order. A behaviour the model never samples receives no
reward. Only adding bidirectional tables to supervised training fixed it.

\paragraph{The 4B model without RL.} The same RL recipe on the 4B model improved KITAB-Bench slightly but lowered
Misraj-DocOCR TEDS by 4.0 points at the release resolution (paired bootstrap 95\% CI $-8.9$ to $-0.7$), and in our
privacy test it wrote one training ID number on a card where it was not printed (0 before RL). A 50/50 weight
average of the two models was worse on runaways. We therefore released the 4B model at the end of supervised
training. The clean annealing stage had already delivered most of its accuracy.

\paragraph{Model size.} A 4B pilot reduced errors by 40--77\% against the 0.8B model on print,
tables and Misraj-DocOCR, but by only about 20\% on handwriting, where our data is scarce. Size is therefore a large
factor in its own right, and this report does not separate its effect from that of the label fixes. The two released
models differ in size, in the number of training samples (640,000 against 1.28 million) and in whether RL was
applied. Training the 0.8B model on the 4B model's schedule would isolate size; we did not run it.

\FloatBarrier
\section{On-device deployment}
\label{sec:device}

We release GGUF builds for llama.cpp~\citep{llamacpp}. At 4-bit (Q4\_K\_M) the 0.8B model is 560\,MB and needs about
1.6\,GB of RAM, and the 4B model is 2.9\,GB. On four KITAB-Bench datasets we saw no clear loss at 4-bit against the
bf16 model. Our phone apps run the 0.8B model fully offline and read the page strip by strip, which brings the first
words in about 2 seconds instead of 22 to 25 in our laptop test with the phone engine. Appendix~\ref{app:device} has the measurements.

\section{Limitations}

Handwriting is usable but less reliable than print (KHATT lines CER 0.107 for the 4B), and historical manuscripts
remain weak (Muharaf 0.27--0.28); on unclear handwriting the model can substitute a familiar word for a rare one.
Decorative calligraphy is not supported, and on Quranic or calligraphic script the model can add marks that are not
printed. Dotted leader lines in tables of contents are not copied. ID and passport fields must be reviewed by a
person; the library reports failed check digits and inconsistent national numbers instead of correcting them. Dot reading falls short of reading every dot by a measured amount: about one confusion per 1,000 letters on
full-resolution book scans, 3 to 4 per 1,000 on public document pages, and more on small renders and line crops (Tables~\ref{tab:dotconf} and
\ref{tab:public}). Diacritic faithfulness is measured on our own held-out sets and on three public sets whose
references keep the marks; we ran two other open systems on those, so the comparison is narrow. Outside documents the models are behind
the best general model. On CC-OCR's multilingual Arabic set, which is mostly scene text, both score below it
(\S\ref{sec:eval}). No controlled
comparison in this report was run at full length, the effect of model size is not separated from that of the label
fixes, and each released model is a single training run
(\S\ref{sec:analysis}).

\section{Ethics and data}

The ID and passport data contains real people's documents, taken from public Roboflow Universe projects (licences in Appendix~\ref{app:data}). We held out evaluation cards with no
image or holder overlap, and we tested whether the models reproduce training ID numbers on other cards. The released
models never did (0 of 633 and 0 of 634 numbers written). We did not ship the 4B checkpoint that failed this test
once. We do not redistribute any ID image, and the holders of these documents did not consent to this use, which is the main
ethical cost of the ID mode. A model trained on real IDs can in principle memorise them; our test above found no
case, but it covers ID numbers only, not names or faces.

The released weights and code are Apache-2.0, and we release no training data. The models run on-premises or fully offline, so documents need
not leave the user's device or network.

\section{Conclusion}

We measure an effect for the label audit with clean annealing, the twins, loop-targeted RL,
the page rule and the inserted attention layers, and none for the ledger or the dot check; reading dots depends mostly on input size. The result is a 0.89B model level with the best published KITAB-Bench result and a
4.75B model with the best published score on both public Arabic benchmarks, by a clear margin on KITAB-Bench and a
narrow one on Misraj-DocOCR. The weights, the inference library, the scorer and our exact predictions are public,
so every number in our benchmark tables can be re-scored; the renderer, the training data and the training code are
not released.

\paragraph{Availability.} Models: \href{https://huggingface.co/SalahALHaismawi/Nuqta-Arabic-OCR-4B}{Nuqta-Arabic-OCR-4B} and
\href{https://huggingface.co/SalahALHaismawi/Nuqta-Arabic-OCR-0.8B}{Nuqta-Arabic-OCR-0.8B} on Hugging Face, with GGUF builds.
Library, phone apps, scorer and benchmark predictions:
\href{https://github.com/SalahAlHaismawi/nuqta-ocr}{\texttt{github.com/SalahAlHaismawi/nuqta-ocr}}.

{\small
\bibliographystyle{plainnat}
\bibliography{refs}
}

\clearpage
\appendix
\section{Training data by family}
\label{app:data}

We collected the data from public sources online and generated part of it synthetically with our own renderer.
Table~\ref{tab:sources} lists the main openly licensed sources we trained on, with the licence each is published
under. The broad mix has 1.63 million image--label pairs. Of these, 1.04 million are pages we rendered ourselves from
openly licensed text or our own, and 0.27 million are real pages from openly licensed sources, which is 52\% of the
0.53 million real pairs. Together that is 1.32 million pairs, or 80\%; they supply 55\% of the samples drawn in the
broad phase and 62\% in annealing, because real pages are drawn more often than rendered ones. The remaining 0.32
million pairs we collected from public sources online: born-digital PDF pages from public web collections, official
gazettes and legal portals, university repositories and journals, digital-library scans of printed books, and
published collections of handwriting. Of these, 0.06 million are pages we rendered from text collected the same
way, which is why the rendered family in Table~\ref{tab:pools} (1.11 million) is larger than the 1.04 million above.
Table~\ref{tab:pools} summarises the 155 training pools by
family. A pool is one set of images with one labelling method; some pools are used with more than one prompt, which
gives 191 pool configurations. We release the trained weights and our code, not the data.

\begin{table}[h]
  \centering\small
  \caption{Openly licensed sources in the training data, with the licence each is published under.}
  \label{tab:sources}
  \renewcommand{\arraystretch}{1.06}
  \begin{tabularx}{\linewidth}{@{}>{\raggedright\arraybackslash}p{5.0cm}>{\raggedright\arraybackslash}X>{\raggedright\arraybackslash}p{4.6cm}@{}}
    \toprule
    Source & Used for & Licence \\
    \midrule
    \multicolumn{3}{@{}l}{\textit{Print and documents}} \\
    Arabic Wikisource, proofread pages with scans on Wikimedia Commons & Book pages with human-proofread text & CC~BY-SA~4.0 (text); public domain, CC0, CC~BY or CC~BY-SA (scans) \\
    United Nations official documents & Born-digital pages and tables with their Word source text & Public domain (UN administrative instruction ST/AI/189/Add.9/Rev.2) \\
    WIPO documents & Word documents and tables & CC~BY~4.0 \\
    Hindawi Foundation books & Book PDFs with their text; text for rendered pages & CC~BY~4.0 (book and cover design); original texts in the public domain \\
    StoryWeaver children's books & Vocalized picture-book pages & CC~BY~4.0 \\
    Smith--Van Dyck Bible, 1899 and 1927 printings & Fully vocalized print & Public domain \\
    Egyptian Court of Cassation rulings & Degraded legal scans & Official texts, outside copyright (Egyptian Law 82/2002, art.~141) \\
    Moroccan Official Gazette lines (Zenodo 21702529) & Gazette lines & CC~BY~4.0 \\
    CORU receipts & Receipts & CC~BY~4.0 \\
    al-Lataif al-Musawwara magazine & Magazine pages, 1917--27 & CC~BY~4.0 \\
    KSTRV2 (Zenodo 17071103) & Scene-text words & CC~BY~4.0 \\
    \midrule
    \multicolumn{3}{@{}l}{\textit{IDs and passports}} \\
    Roboflow Universe, public projects & 7,826 of the 7,846 real card and passport images; the other 20 come from public projects that state no licence & CC~BY~4.0 (7,384), MIT (314), public domain (128) \\
    MIDV-LAIT~\citep{midvlait} & Mock identity documents & CC~BY-SA~2.5 \\
    \midrule
    \multicolumn{3}{@{}l}{\textit{Handwriting and manuscripts}} \\
    RASAM 1 and 2 & Maghribi manuscript lines & Apache-2.0 \\
    BAYBARS and ISKANDAR & Manuscript lines & Etalab Open Licence 2.0 \\
    Agapet Christian Arabic HTR (Zenodo 15473122) & Manuscript lines & CC~BY~4.0 \\
    Omar al-Saleh manuscripts & Handwritten lines by one writer & CC~BY~4.0 \\
    Calliar & Pen-stroke calligraphy & MIT \\
    \midrule
    \multicolumn{3}{@{}l}{\textit{Synthetic pages and text for our renderer}} \\
    QARI 0.2.2 synthetic sets~\citep{qari2025} & Rendered pages, vocalized and news & MIT \\
    Open Hadith Data & Vocalized text for rendering & ODbL~1.0 \\
    WikiNewsMax & Vocalized text for rendering & CC~BY-SA~4.0 \\
    CATT & Vocalized text for rendering & Apache-2.0 \\
    \bottomrule
  \end{tabularx}
\end{table}

\begin{table}[h]
  \centering\small
  \caption{Training pools by family. Pairs are usable image--label pairs after exclusions in the
  broad mix (131 of the pools; the 24 pools added for annealing were not counted). Shares are of samples drawn.}
  \label{tab:pools}
  \begin{tabular}{lrrrr}
    \toprule
    Family & Pools & Pairs (broad mix) & Broad phase & Annealing \\
    \midrule
    Rendered and synthetic & 70 & 1,105,226 & 33.4\% & 29.9\% \\
    Real print and documents & 62 & 335,606 & 49.1\% & 62.8\% \\
    Handwriting & 23 & 193,257 & 17.5\% & 7.2\% \\
    \midrule
    Total & 155 & 1,634,089 & 100\% & 100\% \\
    \bottomrule
  \end{tabular}
\end{table}

\FloatBarrier
\section{Label checks under simulated damage}
\label{app:labels}

\begin{figure}[!ht]
  \centering
  \includegraphics[width=\linewidth]{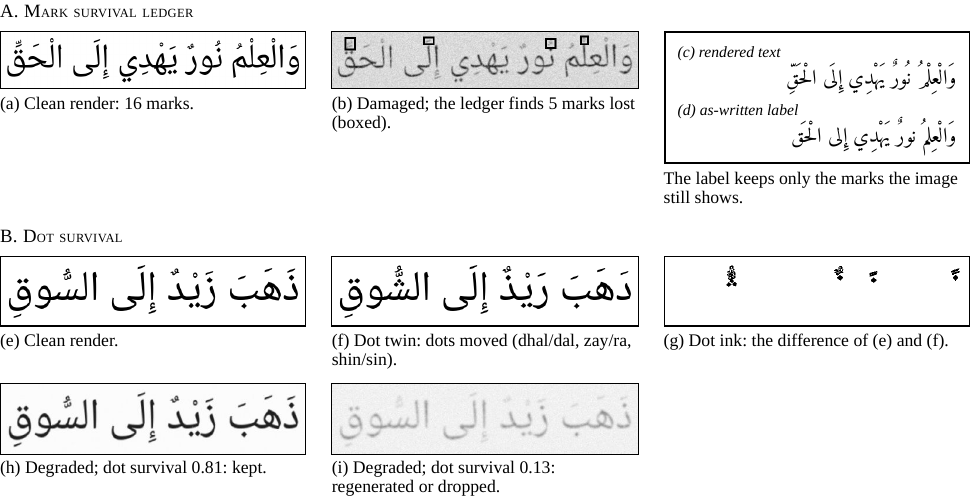}
  \caption{Making labels match images, on lines from our renderer. \textbf{Top, mark survival ledger:} after damage,
  every diacritic is tested for visibility; the five that no longer show (boxed in panel b) are deleted from the
  \emph{as-written} label (d). \textbf{Bottom, dot survival:} the difference between a render and its dot twin is
  exactly the dot ink (g). Both go through the same damage with the same seed; if too little dot ink survives (i), the label
  would assert dots the image no longer shows, so the page is regenerated more gently or dropped.}
  \label{fig:labels}
\end{figure}

Figure~\ref{fig:labels} illustrates the two label checks of \S\ref{sec:render} on lines from our renderer.

\section{Reinforcement learning: settings and reward}
\label{app:rl}

A group has 12 readings: the greedy one and 11 sampled at temperature 0.7. A gradient step uses 16
readings drawn from the rolled-out groups, so it does not hold whole groups; a round has at most 250 to 500 steps at a learning rate of $5\times10^{-6}$ (early rounds) or
$2.5\times10^{-6}$ (the last rounds), with the vision encoder frozen. The policy ratio, taken against the round's
initial model, is clipped at 0.8 below and 2.0 above, and the KL coefficient is 0.02. Development took 17 rounds;
four are in the released model's lineage: one round on each of two annealing runs, whose weights were then averaged,
and two more rounds on the average. Each of these rounds mined 5,000 to 13,500 training pages for loops and found 48
to 420 looping pages, and loop groups were trained five times as often as replay groups.

The page reward is the sum of letter accuracy ($1-\text{CER}$, weight 1), visible-mark F1 (weight 1), a penalty of
1.5 per invented mark per letter (10 on pages whose label is exact by construction) and 0.5 times the share of
printed marks missed, a repetition penalty (weight 1), and coverage terms: a reading longer than
twice the reference, or one that never ends, scores $-1$, below any real reading, and a reading that stops early is
penalised beyond what CER charges. Mark terms are gated by letter accuracy, so a reading cannot earn mark credit on
wrong letters. Later rounds added rewards for table structure (0.5 times TEDS), numbers (0.3 times number F1) and valid ID check
digits, and a penalty for foreign-script leaks. Between rounds we average weights~\citep{soups}. In the last round
the 0.8B model also learned tables from the 4B model's readings of 543 real document pages. These are born-digital
PDF pages from a public web collection that are in no other training pool. We kept a page only if the 4B reading had
a table of at least two rows and did not loop, and we dropped every page that shares a 13-word sequence with any
Misraj-DocOCR reference (six pages) or an 8-word sequence with any of our evaluation references. These labels are
unverified readings by a single model, the exception noted in \S\ref{sec:data}.

\section{Additional measurements}
\label{app:extra}

\paragraph{Inserted layers.} The two 0.8B runs start from the pretrained model and are identical except for the
inserted layers. Each has 1,250 steps of 16 samples (one thirty-second of the full schedule) at 1.6 megapixels on an
earlier version of the data. On 800 held-out real print pages (the first 200 of four internal sets), each run looped
on 62 pages, not all the same ones. On the 715 pages where neither looped, the run with the layers made 23.7 letter
substitutions per 1,000 letters against 27.4 without (paired bootstrap 95\% CI of the difference $-4.3$ to $-3.2$),
and 10.4 against 11.6 confusions between letters that differ only in their dots ($-1.5$ to $-0.9$). On
Misraj-DocOCR its table score (TEDS) was 32.9 against 27.7. KITAB-Bench CER with runaway readings clipped was the
same (0.354 and 0.351). What short runs can and cannot show is discussed in \S\ref{sec:analysis}.

\paragraph{Rendered lines with full, partial, no or wrong marks.} Diacritic F1 on the 60 vocalized book pages of Table~\ref{tab:beyond} is at its ceiling. It reads 0.995 to 0.997 for every checkpoint in
Table~\ref{tab:stages}, including ones that invent 8 to 10 marks per 100 letters on bare text, so it cannot separate
models. We therefore add a harder set: 500 held-out lines from our renderer in which the same kind of text is
printed with all of its marks, with some of them, with none, or with deliberately wrong ones, so that the marks
cannot be guessed from the words. On these lines F1 is 0.961 for the 0.8B and 0.955 for the 4B, and the models write
0.8 and 1.3 marks per 100 letters that are not in the reference. The set also separates the training stages a
little: for the 0.8B model F1 goes from 0.955 at the end of broad training to 0.958 after annealing and 0.961 at
release, and marks not in the reference fall from 1.7 to 1.1 to 0.8 per 100 letters; for the 4B model the two
stages are within noise of each other (0.954 and 0.955, 1.2 and 1.3).

We ran one other system on these lines, QARI-OCR 0.2.2.1~\citep{qari2025}, with its published prompt and greedy
decoding. Lines are closer to the text it was trained on than whole pages are. Its diacritic F1 is 0.78 and it writes
8.0 marks per 100 letters that are not in the reference; on the PATS and SynthesizeAR line sets of KITAB-Bench its CER without diacritics is 0.186
and 0.100, against 0.015 and 0.043 for our 0.8B model under the same scorer. We do not report it on whole pages:
at 2.4 megapixels it returned less than half of the page on 26 of our 60 book pages, a setting it was not built
for. With one other system this is a reference point only. The set is also home ground for us. The lines come from our renderer and include wrong-mark lines, which is the distribution our twins are trained on.

\paragraph{Dot confusions across training history.} Table~\ref{tab:dotconf} re-reads the first 200 pages of two of the
held-out book sets of \S\ref{sec:dots} with four checkpoints. Dot confusions fell from 8.2 and 5.3 per 1,000
letters to 1.3 and 1.4 across the dot fix, and the released models are lower still. Over all four sets we re-read,
the rate fell from 7.2 to 2.5 (paired bootstrap 95\% CI of the difference $-5.0$ to $-4.4$, 753 pages). The two
checkpoints on either side of the fix differ in more than the dot check. The later one was also trained and read at
2.4 megapixels instead of 1.2, and on more data. A controlled run of the dot check alone shows no effect
(Table~\ref{tab:abl}), so we credit the larger input.

\begin{table}[!ht]
  \centering\small
  \caption{Confusions between letters that differ only in their dots, per 1,000 letters, on the first 200 pages of
  two held-out sets of real book pages. ``Ours alone'' is the share of these confusions that the other system of
  \S\ref{sec:dots} does not make on the same page. On older prints that set a final \ar{ي} without its dots, the
  released models copy the letter as printed while the references add the dots, which this count registers as a
  confusion; the two sets shown are those where this does not arise.}
  \label{tab:dotconf}
  \begin{tabular}{lcccc}
    \toprule
    & \multicolumn{2}{c}{Set 1 (165,000 letters)} & \multicolumn{2}{c}{Set 2 (358,000 letters)} \\
    Checkpoint & per 1,000 & ours alone & per 1,000 & ours alone \\
    \midrule
    Last before the dot fix (1.2\,MP) & 8.2 & 96\% & 5.3 & 87\% \\
    First after the dot fix (2.4\,MP) & 1.3 & 85\% & 1.4 & 82\% \\
    Released 0.8B & 0.6 & 76\% & 1.2 & -- \\
    Released 4B & 0.8 & -- & 0.9 & -- \\
    \midrule
    dots.mocr & 1.5 & & 1.9 & \\
    \bottomrule
  \end{tabular}
\end{table}

\section{On-device deployment: details}
\label{app:device}

We release GGUF builds for llama.cpp~\citep{llamacpp}. At 4-bit (Q4\_K\_M) the 0.8B model is 560\,MB and needs about
1.6\,GB of RAM with an 8,192-token context; the 4B model is 2.9\,GB. Table~\ref{tab:gguf} compares the 4-bit build on
CPU with the bf16 model on GPU on the same pages. The differences are at most 0.016 CER and go in both directions;
with 40 images per dataset for the 0.8B model and 20 for the 4B we give no interval and claim only that we saw no
clear loss.

\begin{table}[H]
  \centering\small
  \caption{bf16 (vLLM) against 4-bit GGUF (llama.cpp, CPU): CER on the first 40 (0.8B) and first 20 (4B) images
  of four KITAB-Bench datasets, same prompts, sizes and scoring.}
  \label{tab:gguf}
  \begin{tabular}{lcccc}
    \toprule
    & \multicolumn{2}{c}{0.8B} & \multicolumn{2}{c}{4B} \\
    Dataset & bf16 & Q4\_K\_M & bf16 & Q4\_K\_M \\
    \midrule
    Hindawi (vocalized book pages, recommended size) & 0.031 & 0.028 & 0.026 & 0.022 \\
    PATS-OCR (printed lines) & 0.009 & 0.014 & 0.011 & 0.014 \\
    SynthesizeAR (synthetic lines) & 0.041 & 0.038 & 0.034 & 0.034 \\
    Adab (poetry word crops) & 0.275 & 0.291 & 0.226 & 0.229 \\
    \bottomrule
  \end{tabular}
\end{table}

\paragraph{Settings inside the file.} Chat apps built on llama.cpp often apply their own sampling defaults, a
thinking-mode template and a small image size, each of which degrades OCR. We store Nuqta's settings in the GGUF
metadata: greedy decoding, no repetition penalty, thinking disabled in the chat template, and a minimum image size of
about one megapixel. With no user setup, on the one small page we tested (612$\times$816 pixels) this raised
agreement with a reference reading from 92.9\% to about 98\% of characters. The minimum differs from the library's
2.4 megapixels because the file can only state one minimum for every image, while the page rule enlarges pages and
leaves crops alone. A flat 2.4-megapixel minimum harms word and line crops (\S\ref{sec:inference}) and roughly
doubles CPU time per page (39 against 21 seconds at half the size in our tests), so the file carries a lower flat
value, and our library and apps apply the page rule themselves.

\begin{figure}[!ht]
  \centering
  \includegraphics[width=\linewidth]{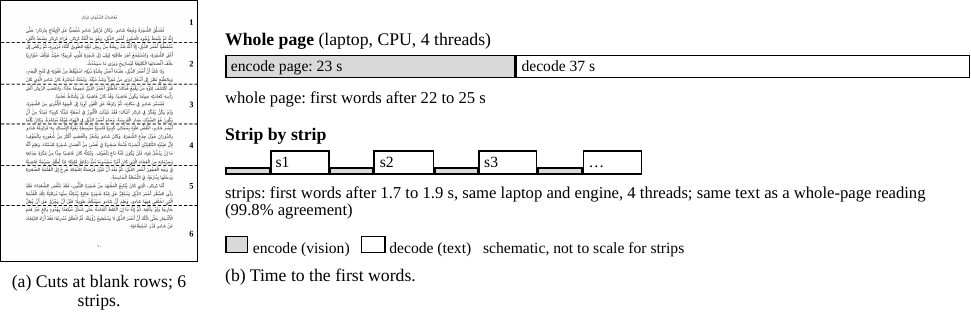}
  \caption{Strip reading. (a) The page is cut only where a whole row of pixels is blank, so no line is
  split. (b) Time to the first words on one laptop with the phone engine and 4 threads: 22 to 25 seconds when the page is
  read whole, 1.7 to 1.9 seconds when it is read strip by strip.}
  \label{fig:strips}
\end{figure}

\paragraph{Strip reading on phones.} Our Android and iPhone apps run the 0.8B model fully offline (CPU on Android,
Metal on iPhone) with a shared C++ engine. On a mid-range Android phone (Redmi Note 15 Pro, 4 threads), a full page at 2.4 megapixels took 34 seconds, of which
25 were image encoding, so no word appeared for about 25 seconds. The apps now cut the page into strips at blank rows, never through ink, and read
strip by strip (Fig.~\ref{fig:strips}). We compared the two ways of reading on one device, a laptop running the
same engine on CPU with 4 threads, two runs each: read whole, the page shows its first words after 22 to 25 seconds
and finishes in 59 to 62; read in strips, the first words appear after 1.7 to 1.9 seconds and the page finishes
in 46 to 47. We have no strip timing from the phone itself. On the one page we compared, a fully vocalized
page of 2,877 characters, the strip reading agrees with the whole-page reading on 99.8\% of characters.

\clearpage
\section{More examples}
\label{app:examples}

\begin{figure}[!ht]
  \centering
  \includegraphics[width=0.92\linewidth]{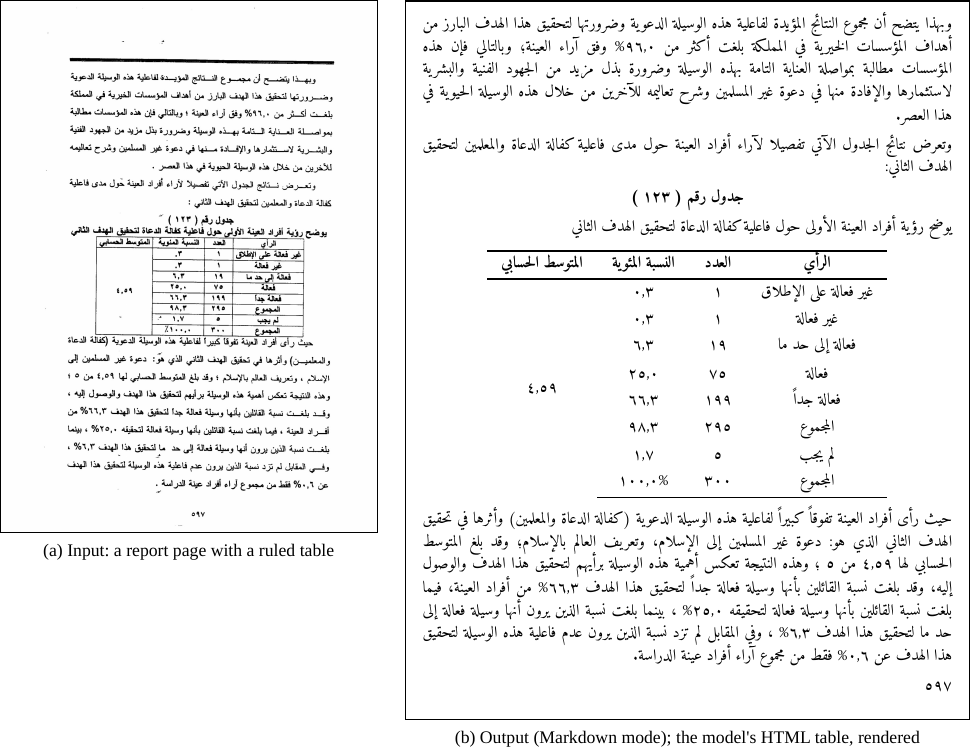}\\[2pt]
  {\small (i) A Misraj-DocOCR page (Apache-2.0), Markdown mode. The table is the model's HTML output, rendered,
  including the merged cell; the text around it stays in reading order.}\\[12pt]
  \includegraphics[width=0.92\linewidth]{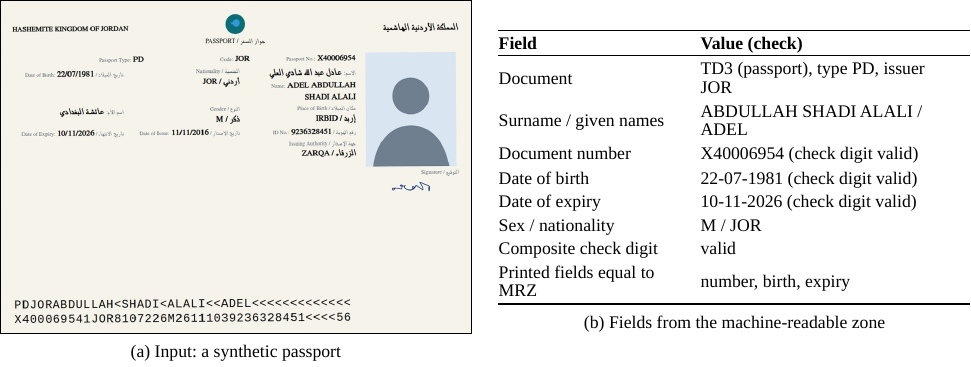}\\[2pt]
  {\small (ii) ID mode on a synthetic passport we generated (no real person's document). The model reads the page;
  the library parses the machine-readable zone, verifies its ICAO check digits and compares it with the printed
  fields.}
  \caption{Nuqta-OCR 4B on a table page and a passport.}
\end{figure}

\end{document}